\documentclass[10pt,twocolumn,letterpaper]{article}

\PassOptionsToPackage{table}{xcolor}
\usepackage{wacv}%

\usepackage{graphicx}
\usepackage{amsmath}
\usepackage{amssymb}
\usepackage{booktabs}
\usepackage{multirow}
\usepackage{makecell}
\usepackage{tabularx}
\usepackage{colortbl}
\usepackage{xcolor}           %
\usepackage{pifont}
\usepackage{xspace}
\usepackage{subcaption}
\usepackage[inline]{enumitem}
\usepackage{microtype}
\usepackage{bm}
\usepackage[accsupp]{axessibility}%

\makeatletter
\renewcommand\paragraph{\@startsection{paragraph}{4}{\z@}{6pt}{-1em}{\normalfont\normalsize\bfseries}}
\makeatother

\definecolor{wacvblue}{rgb}{0.21,0.49,0.74}
\usepackage[breaklinks,colorlinks,allcolors=wacvblue]{hyperref}

\newcommand{\bench}{PlanSight\xspace}
\newcommand{\gemflash}{Gemini~3.8~Flash\xspace}
\newcommand{\gemlite}{Gemini~3.5~Flash-Lite\xspace}
\newcommand{\haiku}{Claude~Haiku~5.5\xspace}
\newcommand{\sonnet}{Claude~Sonnet~5.5\xspace}
\newcommand{\gemargon}{Gemini~4~Argon\xspace}
\newcommand{\gptluna}{GPT-6~Luna\xspace}
\newcommand{\qwen}{Qwen3.8-27B\xspace}
\newcommand{\qwenbig}{Qwen3.5-397B-A17B\xspace}
\newcommand{\glm}{GLM-5.3-Flash\xspace}
\newcommand{\opus}{Claude~Opus~5.5\xspace}
\newcommand{\gptsol}{GPT-6.1~Sol\xspace}
\newcommand{\gptastra}{GPT-6~Astra\xspace}
\newcommand{\task}[1]{\texttt{\small #1}}         %
\newcommand{\grp}[1]{\textsf{#1}}                 %

\makeatletter
\newcommand{\setstat}[2]{\expandafter\def\csname ps@stat@#1\endcsname{#2}}
\newcommand{\setres}[3]{\expandafter\def\csname ps@res@#1@#2\endcsname{#3}}
\DeclareRobustCommand{\ps@missing}[1]{\PackageWarning{plansight}{Undefined number key '#1'}\textbf{\color{red}??\detokenize{#1}}}
\newcommand{\stat}[1]{\ifcsname ps@stat@#1\endcsname\csname ps@stat@#1\endcsname\else\ps@missing{#1}\fi}
\newcommand{\res}[2]{\ifcsname ps@res@#1@#2\endcsname\csname ps@res@#1@#2\endcsname\else\ps@missing{#1/#2}\fi}
\makeatother
\setstat{items_total}{3{,}039}
\setstat{items_real}{870}
\setstat{n_families}{50}
\setstat{n_families_shared}{17}
\setstat{n_groups}{8}
\setstat{variant_synthetic_decoy-row-removed}{38}
\setstat{variant_synthetic_legend-row-removed}{40}
\setstat{variant_synthetic_legend-swapped}{39}
\setstat{variant_synthetic_evidence-removed}{94}
\setstat{variant_synthetic_door-renumbered}{146}
\setstat{variant_synthetic_false-premise}{61}
\setstat{variant_real_legend-row-removed}{50}
\setstat{variant_real_legend-swapped}{28}
\setstat{items_syn_multisheet}{427}
\setstat{n_sheets_used}{156}
\setstat{n_sheets_real}{427}
\setstat{n_real_projects}{78}
\setstat{n_models}{11}
\setstat{n_models_prop}{9}
\setstat{n_eval_sampled}{2{,}754}
\setstat{n_eval_items}{2{,}750}
\setstat{eval_cap}{80}
\setstat{core_n}{30}
\setstat{n_core_syn}{32}
\setstat{n_core_real}{10}
\setstat{ci_hw_syn_core_max}{1.9}
\setstat{ci_hw_real_core_max}{3.6}
\setstat{n_fams_best_below50_syn}{2}
\setstat{group_L_max}{71.4}
\setstat{group_U_max}{46.4}
\setstat{best_overall_model}{GPT-6 Astra}
\setstat{best_overall_core}{81.9}
\setstat{best_overall_core_lo}{80.4}
\setstat{best_overall_core_hi}{83.2}
\setstat{second_overall_model}{Claude Opus 5.5}
\setstat{gap_best_second_overall}{5.4}
\setstat{ci_hw_overall_core_max}{2.1}
\setstat{base_prior_overall_core}{26.7}
\setstat{base_max_overall_core}{26.7}
\setstat{core_gap_med}{7.5}
\setstat{core_gap_proj_med}{3.5}
\setstat{added_Qwen35_n}{2{,}746}
\setstat{added_Qwen35_overall}{34.5}
\setstat{qwenbig_budget_pct}{62}
\setstat{qwenbig_budget}{8{,}192}
\setstat{qwenbig_empty_pct}{4.8}
\setstat{n_models_all}{12}
\setstat{n_models_open_all}{3}
\setstat{worst_overall_core_all}{34.5}
\setstat{n_grounded_items_syn}{834}
\setstat{out_of_frame_max_syn}{40}
\setstat{models_off_frame_list}{\glm}
\setstat{ungrounded_share_syn_max}{62}
\setstat{ungrounded_share_syn_max_model}{Gemini 3.5 Flash-Lite}
\setstat{grounded_gap_syn_min}{2.9}
\setstat{grounded_gap_syn_max}{18.0}
\setstat{grounded_gap_fam_max_ans}{45.3}
\setstat{grounded_gap_fam_max_gr}{23.9}
\setstat{grounded_gap_fam_max_tex}{\task{X.door\_circuits}}
\setstat{n_twin_pairs_syn}{125}
\setstat{fp_reject_syn_max}{100.0}
\setstat{fp_reject_syn_min_prop}{78.3}
\setstat{fp_reject_syn_max_open}{43.3}
\setstat{unans_abstained_syn_max}{69.6}
\setstat{unans_abstained_syn_max_model}{Claude Opus 5.5}
\setstat{unans_T.fixture_circuit_syn_max}{17.5}
\setstat{tfc_named_deleted_circuit}{4.7}
\setstat{tfc_named_n}{430}
\setstat{n_swap_pairs_syn}{39}
\setstat{swap_doc_follow_syn_max}{92.3}
\setstat{swap_doc_follow_syn_min}{10.3}
\setstat{swap_doc_follow_syn_min_models}{\gemlite and \glm}
\setstat{swap_doc_follow_syn_max_models}{\gptastra}
\setstat{models_prior_gt_doc_syn_list}{\gemflash, \gemlite and \glm}
\setstat{matched_fams_n}{8}
\setstat{matched_fams_r}{0.72}
\setstat{matched_fams_r_lo}{0.52}
\setstat{matched_fams_r_hi}{0.84}
\setstat{matched_models_rho}{0.97}
\setstat{matched_model_absdiff_max}{6.3}
\setstat{matched_model_absdiff_median}{2.3}
\setstat{matched_famdiff_absmax}{27.0}
\setstat{a0_n_models}{3}
\setstat{a0_n_runs}{3}
\setstat{a0_med_abs_syn_max}{1.2}
\setstat{text_gain_open_min}{13.2}
\setstat{text_gain_open_max}{15.4}
\setstat{text_null_list}{\gptluna and \haiku}
\setstat{coords_px_max_drop}{23.7}
\setstat{coords_px_max_drop_model}{Gemini 4 Argon}
\setstat{abl_frontier_native_syn}{+0.3}
\setstat{abl_frontier_native_real}{$-$5.0}
\setstat{abl_frontier_px_max_drop}{39.1}
\setstat{abl_frontier_px_min_drop}{26.3}
\setstat{a2_max_drop_syn}{39.1}
\setstat{renum_pairs_T.door_link_renum}{75}
\setstat{renum_T.door_link_renum_n_drop}{9}
\setstat{renum_T.door_link_renum_drop_max}{18.0}
\setstat{fig4_n_ground_syn}{834}
\setstat{fig4_n_ground_real}{210}
\setstat{symbin_lt10}{25.9}
\setstat{symbin_ge10_min}{48.9}
\setstat{symbin_ge10_max}{51.9}
\setstat{fams_best_below50_list}{\task{T.fixture\_circuit} and \task{U.route}}
\setstat{model_list_open}{\qwen and \glm}
\setstat{group_best_max}{95.8}
\setstat{common_res_px_median}{2{,}274}
\setstat{symbol_pct_long_side}{0.59}
\setstat{cx_ratio_lo}{2.5}
\setstat{cx_ratio_hi}{2.7}
\setstat{cx_slope}{8.5}
\setstat{cx_slope_lo}{0.6}
\setstat{cx_slope_hi}{12.9}
\setstat{cx_n_items}{238}
\setstat{n_floors_total}{40}
\setstat{n_sheets_total}{240}
\setres{claude-haiku-5-5}{abl_a2_px1024_syn_abs}{25.9}
\setres{gemini-3.8-flash}{abl_a2_media_low_syn_abs}{23.4}
\setres{glm-5.3-flash}{abl_coords_px_pf1_a}{0.07}
\setres{glm-5.3-flash}{abl_coords_px_pf1_b}{0.19}

\newcommand{\rd}[1]{#1}
\newcommand{\cmark}{\ding{51}}
\definecolor{abgrey}{gray}{0.55}
\newcommand{\xmark}{\ding{55}}

\newcommand{\papertitle}{\bench: Grounded Question Answering on Construction Drawing Sets}
\title{\papertitle}

\newcommand{\plansightauthornames}{Volodymyr Budzan\textsuperscript{1} \quad Vasyl Borsuk\textsuperscript{1,2} \quad Eduard Anton\textsuperscript{1} \quad Oleksandr Gureiev\textsuperscript{1}}
\newcommand{\plansightaffiliations}{\textsuperscript{1}Buildcheck, USA \qquad \textsuperscript{2}Lviv Polytechnic National University, Ukraine}
\newcommand{\plansightemails}{{\tt\small \{volodymyr,vasyl,eduard,alex\}@buildcheck.ai}}
\author{\plansightauthornames\\
\plansightaffiliations\\
\plansightemails}

\hypersetup{pdftitle={PlanSight: Grounded Question Answering on Construction Drawing Sets},pdfauthor={Volodymyr Budzan; Vasyl Borsuk; Eduard Anton; Oleksandr Gureiev}}

\begin{document}
\twocolumn[{%
\renewcommand\twocolumn[1][]{#1}%
\maketitle
\begin{center}
  \includegraphics[width=\textwidth]{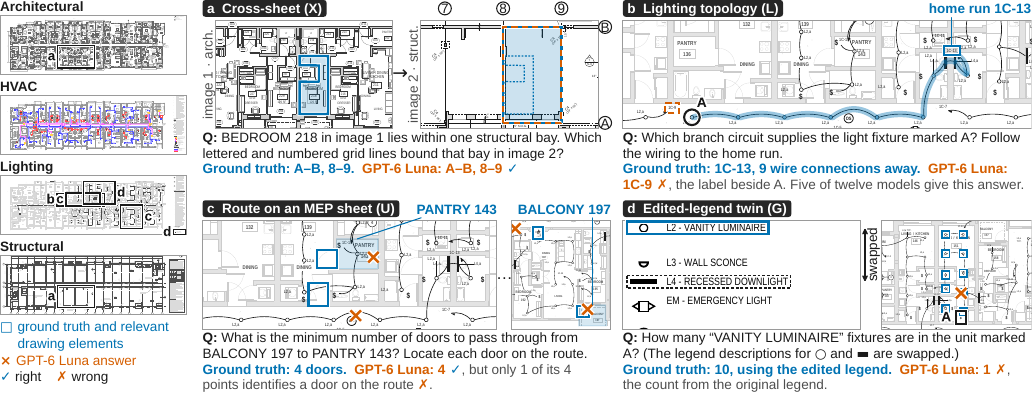}
  \vspace{-1.4em}
  \captionof{figure}{\textbf{Four questions about the same synthetic floor.} Boxes a--d mark the enlarged areas.
  Ground truth (\textcolor[HTML]{0072B2}{blue}) is calculated automatically. \rd{\gptluna~\cite{openai2026gpt6luna}
  (\textcolor[HTML]{D55E00}{vermilion}) reports the nearby circuit label instead of the label at the home run (b), points to the wrong
  doors (c) and follows the original legend (d).}}
  \label{fig:teaser}
\end{center}
\vspace{0.4em}

}]
\begin{abstract}
Answering questions about construction drawings often requires reading symbols, labels and connections across
several sheets. Most existing benchmarks for multimodal large language models (MLLMs) use single-sheet
multiple-choice questions without checking whether models can locate relevant elements. We introduce \bench, a
benchmark with \stat{items_total} multistep questions in \stat{n_families} task types, using one to three
architectural, HVAC, lighting or structural drawings. Models must align floor plans across sheets and, when required,
point to relevant elements. We use ground truth annotations to calculate answers automatically and identify these
elements. We review each example and score both answers and coordinates. Our generator produces aligned synthetic
drawings with annotations. We create controlled pairs, called twins, by editing text in vector PDFs. We generate
questions about real drawings using manually created ground truth annotations.
\rd{The \stat{n_models_all} MLLMs we evaluate score between \stat{worst_overall_core_all} and \stat{best_overall_core} out of
100.} \rd{The best baseline without images scores \stat{base_max_overall_core}.} \rd{Models struggle most with tracing
thin wires and finding routes.} \rd{They often answer correctly but point to the wrong elements, and fail to notice
when tags or labels are deleted.} \rd{Lower image resolution reduces scores by up to \stat{a2_max_drop_syn} points.}
\rd{For \stat{matched_fams_n} shared task types with enough evaluation examples, synthetic and real scores rank
models almost identically (Spearman $\rho=\stat{matched_models_rho}$), so synthetic scores are a good estimate of how
models rank on real drawings.} We will release the synthetic tasks and
evaluation code.
\end{abstract}

\section{Introduction}
\label{sec:intro}

Construction drawings show what to build and how to build it. Real-world floor plans contain tiny symbols that even
frontier models can struggle to read: in our dataset, the median legend symbol size is about
\stat{symbol_pct_long_side}\,\% of the median length of a sheet's longer side. Legends help explain what these
symbols mean, but understanding a floor plan requires more than recognizing individual symbols. Most of its useful
information lies in the connections and associations between elements. For example, a model must match a door tag to
the correct door or trace the wire connecting light fixtures to the electrical panel.

A key challenge is combining information from different drawings of the same floor. Architectural, mechanical,
electrical and structural sheets describe the same floor, but the drawings are usually placed differently on each
sheet. A model must align these drawings before it can connect information across disciplines. Researchers have
proposed using multimodal
large language models (MLLMs) to check building-code compliance, estimate quantities of materials and components, and
coordinate work across disciplines~\cite{jung2026drawingvqa,mankodiya2026aecbench}.

Current construction drawing benchmarks are limited in size or in the range of task types they cover. Most use
multiple-choice questions, with people or language models writing or checking the
answers~\cite{jung2026drawingvqa,shen2026archsibench,kou2026mechvqa,kondratenko2026aecvbench}. Prior benchmarks for construction
drawings do not test whether models can align drawings from multiple sheets. They also do not check whether models
locate the relevant drawing elements. The main obstacle is creating reliable ground truth annotations.

We introduce \bench, a benchmark with \stat{items_total} questions about architectural, HVAC (heating, ventilation and
air-conditioning), lighting and structural floor plans (\cref{fig:teaser}). Each question requires solving several
subtasks. Tasks include matching a door tag to a door, tracing a
light fixture to its circuit, measuring a room using the scale bar and finding the same object across two or three
sheets. As in CLEVR~\cite{johnson2017clevr}, we calculate each answer automatically from ground truth annotations. The model locates the relevant drawing elements with
points. An answer counts as \emph{grounded} only when both the answer and the predicted locations meet the scoring
criteria. To our knowledge, \bench is the only construction drawing benchmark that calculates every answer
automatically from ground truth annotations and checks whether models locate the relevant drawing elements
(\cref{tab:comparison}).

We generate tasks using ground truth annotations recorded by our synthetic drawing generator (\cref{fig:pipeline}).
The synthetic drawing generator starts with a building layout, such as a semantic segmentation mask, and creates an
architectural sheet as a vector PDF. It then creates aligned HVAC, lighting and structural sheets. As it generates each PDF, the
generator records the exact location of drawing elements and text. We create controlled pairs of examples, called \emph{twins}, by editing text in the PDFs. We use the same process to generate
\stat{items_real} questions about real construction drawings from manually created ground truth annotations (semantic
segmentation masks and object bounding boxes). We use this set to test whether results on synthetic drawings transfer
to real ones.

\rd{We evaluate \stat{n_models_all} MLLMs on the benchmark (\cref{sec:exp}). Overall scores, the mean of the synthetic and real splits, range from \stat{worst_overall_core_all} to
\stat{best_overall_core}.} \rd{We establish an image-blind baseline, which scores
\stat{base_prior_overall_core}, by choosing the most frequent answer from other floors (\cref{tab:main}).} \rd{Models
produce their weakest results on task types that require tracing connections, such as the wiring of a lighting
circuit.} \rd{Models often give the right answer but fail to locate the relevant drawing elements.} \rd{Most models
correctly reject questions about tags that do not exist in the drawings.} In a separate test, we remove a required tag,
label or legend row from an otherwise answerable example. \rd{Models are less reliable in this test: no model declines to answer
more than \stat{unans_abstained_syn_max}\,\% of these questions.} \rd{A key practical result is that synthetic and real data give almost
identical model rankings (Spearman $\rho=\stat{matched_models_rho}$~\cite{spearman1904proof}).} \rd{This comparison uses the
\stat{matched_fams_n} shared task types with enough evaluation examples.}

\noindent Our contributions are:
\begin{itemize}[nosep,leftmargin=*,topsep=2pt]
  \item \textbf{Benchmark.} \bench contains \stat{items_total} questions in \stat{n_families} task types across four
  disciplines. Each question uses one to three sheets. We will release the synthetic tasks and evaluation
  code.
  \item \textbf{Data generation method.} Our method creates aligned architectural, HVAC, lighting and structural
  drawings with exact ground truth annotations for every element. We create controlled pairs of examples, called twins, by editing text in the PDFs and verifying the
  changes (\cref{sec:data}).
  \item \textbf{Evaluation.} \rd{We test \stat{n_models_all} MLLMs and identify the task types on which models perform best
  and worst.} \rd{A set of ablations shows which inference settings give better
  results.} \rd{On task types present in both datasets, scores on synthetic and real drawings rank the models almost
  identically (\cref{sec:exp}).}
\end{itemize}

\section{Related Work}
\label{sec:related}

\begin{table*}[t]
  \centering\footnotesize
  \setlength{\tabcolsep}{3.4pt}
  \begin{tabular}{@{}llrrclcccc@{}}
    \toprule
    Benchmark & Input & \#Q & \#Img & Multi & Answer & GT & Grnd. & Ctrl. & Data \\
    \midrule
    ChartMuseum~\cite{tang2025chartmuseum} & Real-world charts & 1,162 & 928 & \xmark & open & H & \xmark & -- & R \\
    ReasonMap~\cite{feng2026reasonmap} & Transit maps & 1,008 & 30 & \xmark & route & P+H & \xmark & -- & R \\
    ScreenSpot-Pro~\cite{li2025screenspotpro} & Professional GUIs & 1,581 & 1,581 & \xmark & point & H & \cmark & -- & R \\
    MMSI-Bench~\cite{yang2026mmsi} & Scene photos & 1,000 & 1,990 & \cmark & MC & H & \xmark & -- & R \\
    SpatialViz-Bench~\cite{wang2026spatialviz} & Rendered 2D/3D shapes & 1,180 & -- & \xmark & MC & P+H & \xmark & -- & S \\
    \midrule
    FloorplanQA~\cite{rodionov2026floorplanqa} & Room layouts (JSON) & 16,000 & 2,000$^\ddagger$ & -- & open & P & \xmark & E & S \\
    AECV-Bench~\cite{kondratenko2026aecvbench} & Floor plans, drawings & 120+192 & 120+21 & \xmark & open & L+H & \xmark & -- & R \\
    ArchSIBench~\cite{shen2026archsibench} & Plans, sections, photos & 3,000 & -- & \cmark & MC & H & \xmark & -- & R \\
    MechVQA~\cite{kou2026mechvqa} & Mechanical drawings & 20,778 & 3,281 & \xmark & open & L+P+H & \xmark & E & R \\
    DrawingVQA~\cite{jung2026drawingvqa} & Structural sheets & 92 & 58 & \cmark & MC+open & H & \xmark & -- & R \\
    AEC-Bench~\cite{mankodiya2026aecbench} & Drawing sets, specs (6 disc.) & 196 & -- & \cmark & findings & H & \xmark & E & R \\
    \midrule
    \textbf{\bench} & Arch., HVAC, lighting, struct.\ plans & \stat{items_total} & \stat{n_sheets_used}+\stat{n_sheets_real}$^\dagger$ & \cmark & open + points & P & \cmark & E+A & S+R \\
    \bottomrule
  \end{tabular}
  \caption{\textbf{\bench and related benchmarks.} The top block covers other image types; the middle block
  covers floor plans and construction drawings.
  Multi indicates whether any questions span multiple images or
  sheets. GT shows how the ground truth answers are obtained: written by people (H),
  drafted by language models and checked by people or other models (L), or calculated automatically from structured
  data (P). Grnd.\ indicates whether the score checks localization. Ctrl.\ indicates edited inputs (E) or questions that
  require the model to abstain (A). Data identifies real (R) or synthetic (S) images. A dash means that the value is
  not reported or does not apply. AECV-Bench includes counts of doors, windows and rooms on 120 plans, and 192
  questions about 21 drawings. DrawingVQA has 58 images from 33 drawings and 90 MC + 2 open questions.
  $^\dagger$Counts include synthetic and real sheets. $^\ddagger$Layouts are given as JSON text.}
  \label{tab:comparison}
\end{table*}

\paragraph{Documents, charts, maps and screens.} Early document and chart benchmarks focused on scanned pages and common
chart types~\cite{mathew2021docvqa,masry2022chartqa}. Later benchmarks added questions that require information from the
image itself~\cite{wang2024charxiv,tang2025chartmuseum}. MMMU includes diagrams from college exams~\cite{yue2024mmmu}. MapBench
and ReasonMap check routes against structured map data~\cite{xing2025mapbench,feng2026reasonmap}. V* and ScreenSpot-Pro
test whether models can find small targets in large images~\cite{wu2024vstar,li2025screenspotpro}. ScreenSpot-Pro
accepts a click only if it falls inside the target bounding box. Reading construction drawings requires all these skills. \bench
also checks whether models locate the relevant drawing elements.

\paragraph{Automatically calculated answers and controlled edits.} CLEVR and GQA calculate answers automatically from scene graphs. This
produces exact ground truth answers at low cost~\cite{johnson2017clevr,hudson2019gqa}. Recent benchmarks use the same approach for programmatically generated spatial
puzzles~\cite{wang2026spatialviz}, icon grids~\cite{weng2026oddgridbench} and videos of a hidden
state~\cite{liu2026videoreasonbench}. Editing an image can reveal whether a model uses the image or relies on prior knowledge.
VLMBias changes one part of a familiar object~\cite{vo2026vision}. BLINK-Twice uses pairs of edited
images~\cite{ye2025blinktwice}, and MM-UPD tests whether a model can withhold its answer~\cite{miyai2025upd}. Our twins change
one feature by editing text in a vector PDF, leaving the rest of the drawing unchanged.

\paragraph{Floor plans and construction drawings.} Synthetic architectural drawings have long been used to test symbol
detection. Their ground truth annotations are known because they come from the drawing
generator~\cite{delalandre2010synthetic}. Recognition datasets provide annotations for raster floor
plans~\cite{kalervo2019cubicasa5k,ganon2025waffle}, vector elements in CAD
drawings~\cite{fan2021floorplancad,luo2025archcad} and graphs of rooms and their
connections~\cite{abouagour2025resplan}. FloorplanQA also calculates answers automatically. The model receives
the floor layout as JSON text rather than a drawing~\cite{rodionov2026floorplanqa}. ARCH-B draws its answers from a dataset
that pairs photographs of buildings with their plans~\cite{parikh2026archb}. DrawingVQA and ArchSIBench use human-written
answers~\cite{jung2026drawingvqa,shen2026archsibench}. In AECV-Bench and MechVQA, language models draft many of the
answers~\cite{kondratenko2026aecvbench,kou2026mechvqa}. AEC-Bench tests cross-references in real drawing sets and scores structured findings~\cite{mankodiya2026aecbench}. Among the benchmarks in
\cref{tab:comparison}, only \bench combines drawing images as input, automatically calculated answers and checks that
models locate the relevant drawing elements. Its questions also span drawings from four disciplines.

\section{The \bench Benchmark}
\label{sec:bench}

\bench tests whether models can understand construction drawings, combine information across sheets and locate the
relevant drawing elements.

\subsection{Benchmark design and task types}
\label{sec:bench:design}
\label{sec:bench:families}

Each example contains one question and images of one to three drawings of the same floor. For each task type, we
generate questions and calculate the correct answers automatically from ground truth annotations. We also identify the
relevant drawing elements, record their locations as boxes, points or paths, and define the scoring rule. Each question
identifies its target with a marker or a label that appears only once on the sheet. We keep only examples with an unambiguous ground truth answer. For example,
in a question about an evacuation route, the nearest exit must be clearly closer than the next nearest exit.

Every example requires the model to recognize small symbols and read rotated text. The
model must abstain when the relevant drawing elements are missing.

We organize the \stat{n_families} task types into \stat{n_groups} groups. Four groups cover individual disciplines:
architecture (\grp{A}), HVAC (\grp{H}), lighting (\grp{L}) and structures (\grp{S}). Group \grp{G} covers legends and
notes. \Cref{tab:families} summarizes the core task types. Group
\grp{U} asks architectural questions about the faint floor plan shown beneath the HVAC and lighting foreground drawing
elements. We use this group to measure how lines on MEP (mechanical, electrical and plumbing) sheets affect a model's
ability to read the underlying floor plan. Group \grp{X} combines information from two or three drawings. Group \grp{T} contains the controlled twins and false-premise questions described in
\cref{sec:bench:twins}.

For each of the \stat{items_syn_multisheet} examples
that use multiple sheets, we add random margins to every sheet after the first. The drawings no longer line up, so the
model must align them to answer questions. In most of these examples, the label or marker that identifies the target appears
on only one sheet. Every example that requires a measurement includes a scale bar or a printed drawing scale. We use the same generation process to create examples
from real drawings for \stat{n_families_shared} task types (\cref{sec:data:real}).

\begin{table*}[t]
  \centering\scriptsize
  \renewcommand{\task}[1]{\texttt{#1}}%
  \setlength{\tabcolsep}{1.2pt}%
  \def\FamilyListLeft{%
\multicolumn{4}{@{}l}{\textbf{\grp{A}}~architectural (one architectural sheet)} \\
\quad\task{area} & Estimate a room's floor area from the scale bar & \textbf{93} & \textbf{89} \\
\quad\task{door\_link} & Identify a labeled door's connected spaces and swing direction & \textbf{83} & 7 \\
\quad\task{door\_neighbors} & List the rooms entered from a room through one doorway & \textbf{39} & -- \\
\quad\task{egress} & Find the nearest exit and walking distance from a marked point & \textbf{39} & -- \\
\quad\task{room\_function} & Infer an unnamed room's function from its fixtures & 5 & \textbf{66} \\
\quad\task{room\_function\_x} & Infer room function from fixtures after deleting its name & \textbf{52} & \textbf{127} \\
\quad\task{route} & Find the route through the fewest doors between two rooms & \textbf{70} & 11 \\
\quad\task{windowless} & Find rooms with no exterior window or door & 13 & \textbf{39} \\
\addlinespace[2pt]\multicolumn{4}{@{}l}{\textbf{\grp{G}}~legends and notes (one architectural, HVAC or lighting sheet)} \\
\quad\task{keynote} & Find a drawing note and where it applies & \textbf{119} & -- \\
\quad\task{legend\_count} & Count symbols matching a legend description & \textbf{81} & \textbf{189} \\
\quad\task{legend\_missing} & Symbol count with the required legend row deleted & \textbf{78} & \textbf{100} \\
\quad\task{legend\_swap} & Count symbols with two legend descriptions swapped & \textbf{78} & \textbf{56} \\
\addlinespace[2pt]\multicolumn{4}{@{}l}{\textbf{\grp{H}}~HVAC (one HVAC sheet)} \\
\quad\task{trace} & Trace ducts from an air terminal to its HVAC unit & \textbf{71} & -- \\
\addlinespace[2pt]\multicolumn{4}{@{}l}{\textbf{\grp{L}}~lighting (one lighting sheet)} \\
\quad\task{circuit} & Find all light fixtures on a given circuit & \textbf{55} & -- \\
\quad\task{fixture\_circuit} & Trace a light fixture's wiring to its circuit & \textbf{79} & -- \\
\quad\task{typ} & Find light fixtures covered by a TYP.\ tag & \textbf{33} & -- \\
\quad\task{wire\_trace} & Trace luminaire wiring past a nearby decoy circuit label & \textbf{76} & -- \\
}
\def\FamilyListRight{%
\multicolumn{4}{@{}l}{\textbf{\grp{S}}~structural (one structural sheet)} \\
\quad\task{columns\_on\_line} & Count columns on a given grid line & \textbf{82} & \textbf{35} \\
\quad\task{grid\_dist} & Find the distance between two grid lines & \textbf{72} & \textbf{32} \\
\addlinespace[2pt]\multicolumn{4}{@{}l}{\textbf{\grp{T}}~controls: twins and false premises (\cref{sec:bench:twins})} \\
\quad\task{door\_circuits\_renum} & \task{X.door\_circuits}; door tags renumbered & \textbf{42} & -- \\
\quad\task{door\_link\_renum} & \task{A.door\_link}; door tags renumbered & \textbf{79} & -- \\
\quad\task{fixture\_circuit} & \task{L.fixture\_circuit}; circuit labels deleted & \textbf{92} & -- \\
\quad\task{phantom} & Ask about a nonexistent tag & \textbf{61} & 4 \\
\quad\task{route} & \task{A.route}; room label deleted & \textbf{46} & 3 \\
\quad\task{trace} & \task{H.trace}; unit tag deleted & \textbf{32} & -- \\
\addlinespace[2pt]\multicolumn{4}{@{}l}{\textbf{\grp{U}}~MEP underlay: \grp{A} questions on an HVAC or lighting sheet} \\
\quad\task{area} & \task{A.area} on the underlay & \textbf{76} & \textbf{104} \\
\quad\task{route} & \task{A.route} on the underlay & \textbf{46} & 2 \\
\addlinespace[2pt]\multicolumn{4}{@{}l}{\textbf{\grp{X}}~cross-sheet: two or three sheets of one floor} \\
\quad\task{ceiling\_clash} & Find air terminals that overlap light fixtures (H+L) & \textbf{30} & -- \\
\quad\task{door\_circuits} & Find a room's circuits using its door tag (A+L) & \textbf{48} & -- \\
\quad\task{room\_bay} & Find the grid lines bounding a room's structural bay (A+S) & \textbf{34} & -- \\
\quad\task{shear\_penetration} & Find ducts crossing a marked concrete wall (S+H) & \textbf{56} & -- \\
\quad\task{shear\_rooms} & Find rooms beside a marked concrete wall (S+A) & \textbf{43} & -- \\
\quad\task{unit\_services} & Count a housing unit's bedrooms, supply-air outlets and light fixtures (A+H+L) & \textbf{34} & -- \\
\quad\task{wall\_thickness} & Find the wall thickness between two rooms (A+S) & \textbf{40} & -- \\
\midrule\multicolumn{2}{@{}l}{all 50 task types} & 2{,}169 & 870 \\
}
\def\FamilyListN{34}
  \renewcommand{\arraystretch}{0.9}%
  \begin{minipage}[t]{0.48\textwidth}%
    \begin{tabularx}{\linewidth}[t]{@{}l>{\raggedright\arraybackslash}Xrr@{}}
      \toprule
      Name & Task & Syn. & Real \\
      \midrule
      \FamilyListLeft
      \bottomrule
    \end{tabularx}
  \end{minipage}\hfill
  \begin{minipage}[t]{0.50\textwidth}%
    \begin{tabularx}{\linewidth}[t]{@{}l>{\raggedright\arraybackslash}Xrr@{}}
      \toprule
      Name & Task & Syn. & Real \\
      \midrule
      \FamilyListRight
      \bottomrule
    \end{tabularx}
  \end{minipage}
  \caption{\textbf{The \FamilyListN{} task types that are core in at least one split of \bench}. IDs combine the group and row
  name (e.g., \task{A.route}). Syn.\ and Real count examples per split; bold counts mark the splits in which a task
  type is core, with at least \stat{core_n} evaluated examples (\cref{sec:bench:scoring}). For \grp{X}, parentheses
  give sheet order: architectural (A), HVAC (H), lighting (L) and structural (S).}
  \label{tab:families}
\end{table*}

\subsection{Controlled twins}
\label{sec:bench:twins}

We create controlled pairs of examples, called \emph{twins}, by editing only text in the vector PDF. In one twin, we
delete the tag or label needed to answer the question. The correct response is then to abstain. In the paired example,
we delete the same kind of text elsewhere on the sheet.
Comparing the pair shows whether the model notices that a relevant drawing element is missing or simply reacts to any
edit. We apply the same edits to legend rows, removing either a relevant row or an unrelated row. In a
\emph{legend-swapped} twin, we exchange two descriptions in the legend. The correct count follows the edited legend.
Our synthetic door tags use a common numbering convention: the door number identifies its room. For example, door
115A belongs to room 115. In \emph{door-renumbered} twins, we replace every door tag with a number that matches no
room number. We update the door number in the question; the ground truth answer stays the same. \emph{False-premise} questions refer to a
tag or circuit that does not appear anywhere on the drawing. The synthetic split contains
\stat{variant_synthetic_evidence-removed} twins with a required tag or label removed and
\stat{variant_synthetic_legend-row-removed} twins with a required legend row removed. Every tag or label twin and
\stat{variant_synthetic_decoy-row-removed} of the legend-row twins have a paired example with an unrelated tag, label
or row removed. The split also contains \stat{variant_synthetic_legend-swapped} legend-swap
pairs, \stat{variant_synthetic_door-renumbered} door-renumbered twins and \stat{variant_synthetic_false-premise}
false-premise questions. The real split contains \stat{variant_real_legend-row-removed} legend-row pairs and
\stat{variant_real_legend-swapped} legend-swap pairs. It also contains a small number of twins with a required tag or
label removed and false-premise questions.

\subsection{Scoring}
\label{sec:bench:scoring}

Models return a single JSON object and locate relevant drawing elements with $(x,y)$ points. Coordinates range from 0
to 1000 along each image axis. Every prompt allows the response ``insufficient evidence''. This response scores 0 when
the question can be answered. The scorer uses fixed rules to normalize and match labels, compare routes and check
counts. Measured quantities must fall within a specified tolerance, such as $\pm$10\,\% for areas. We match each
predicted point to at most one bounding box of a relevant drawing element, and each box to at most one point (a maximum bipartite matching~\cite{kuhn1955hungarian}). We then
score these matches with F1~\cite{vanrijsbergen1979ir}.
Let $\mathcal{G}$ be the set of examples that require both an answer and the locations of relevant drawing elements.
For each example $i\in\mathcal{G}$, $\mathcal{A}_i$ contains the answer parts, and $s_{i,a}\in[0,1]$ is the score of
part $a$. $P_i$ is the F1 score of the predicted points. The threshold $\tau_i$ depends on the task type and ranges
from 0.5 to 0.99. We count an answer as correct only when every part receives full credit:
$c_i=\mathbf{1}[s_{i,a}=1\ \forall a\in\mathcal{A}_i]$. \emph{Answer accuracy} (AA) measures how often the answer is
correct. \emph{Grounded accuracy} (GA) also requires the point F1 score to meet the threshold:
\begin{equation}
  \mathrm{AA}=\frac{1}{|\mathcal{G}|}\sum_{i\in\mathcal{G}} c_i,\qquad
  \mathrm{GA}=\frac{1}{|\mathcal{G}|}\sum_{i\in\mathcal{G}} c_i\cdot\mathbf{1}\big[P_i\ge\tau_i\big].
  \label{eq:ga}
\end{equation}

For each task type, we calculate the mean score across examples on a scale from 0 to 100. A task type is \emph{core} in a
split when the evaluation sample contains at least \stat{core_n} examples of that type. The benchmark score, called
\emph{core macro}, is the mean score across the core task types in a split. The main score, \emph{Overall}, is the
mean of the synthetic and real core macros. We exclude the scores of task types with
fewer than \stat{core_n} evaluated examples from all averages.

\section{Building the Dataset}
\label{sec:data}

\subsection{Generating synthetic drawings}
\label{sec:data:synthetic}

\begin{figure*}[t]
  \centering
  \includegraphics[width=\textwidth]{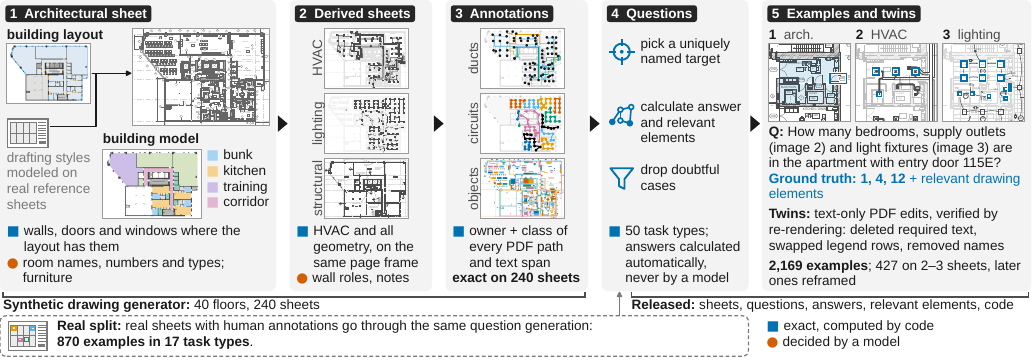}
  \caption{\textbf{How \bench generates drawings and questions.} Code generates the geometry and annotations and
  calculates the answers ({\color[HTML]{0072B2}$\blacksquare$}). Language models choose room functions and furniture,
  assign roles to structural walls and write notes ({\color[HTML]{D55E00}\large$\bullet$}). }
  \label{fig:pipeline}
\end{figure*}

The tasks require ground truth annotations of door opening directions, duct connections and airflow, lighting
circuits and their home runs (wires back to the electrical panel), and structural grids with dimensions. We also need
annotations that link every symbol to its legend entry and record the alignment between sheets. Our real drawings
have only some of these annotations. Adding the rest by hand would require experts from every discipline. We
therefore generate synthetic drawing sets and record exact ground truth annotations as we draw them
(\cref{fig:pipeline}).

\paragraph{The drawing generator.} The generator starts with a floor layout that specifies the walls, doors, windows
and room outlines. (1) The generator creates an architectural drawing as a vector PDF, using a drafting style based on
a real reference drawing. It adds dimension annotations and door tags, and places text without overlaps. Language
models make only design choices, such as room names and furniture. Code checks every model output. (2) The generator
places the HVAC, lighting and structural drawings in the same position on the page as the architectural drawing. Code places the HVAC units and determines duct routes and sizes. It uses the
lumen method~\cite{rea2000iesna} to set the number of light fixtures and divides a wiring network without loops into circuits. It also
draws the structural grid, walls and columns. (3) As it writes each PDF, the generator records which object each
drawn path and piece of text belongs to. Rendering the annotated paths and text again reproduces every sheet exactly,
pixel for pixel. In step (4), we use these annotations to generate questions and calculate their answers
automatically. Step (5) creates twins and changes the page margins for alignment tasks. The generator produced
\stat{n_sheets_total} drawing sheets for \stat{n_floors_total} floors. We rendered the sheets at 150--200\,dpi.
Several reviewers checked the drawings and the annotations for relevant drawing elements in every task type. We fixed
the problems they found in the generator.

\subsection{Real split}
\label{sec:data:real}

We use the same generation process on real drawings whenever the required ground truth annotations are available.
Architectural tasks and group \grp{U} use room segmentations created by human annotators. Legend tasks use human
annotations of each legend row and its corresponding symbols. Structural tasks use human annotations of columns and
grid lines. We extract room names from the PDF text layer. The real split contains \stat{items_real} examples across
\stat{n_families_shared} task types from \stat{n_real_projects} projects. The other task types require
annotations that our real drawings do not yet have, such as duct connections, circuits and alignment between sheets.

\subsection{Quality control}
\label{sec:data:qc}

We apply the scoring rule to every ground truth answer and keep the example only if it receives a score of 1.0. We
also check that the label used to identify the target appears only once. For most task types with multiple sheets, the label
must appear on only one sheet. We apply the same drawing quality checks to both splits. These checks reject rooms
with gaps in walls, duplicate walls and sheets that do not match the architectural plan. A human reviewer also checked
and approved every example. We evaluate three baselines that do not use
images: always abstain, choose the most frequent answer from other floors, or return an empty answer.

\section{Experiments}
\label{sec:exp}

\definecolor{mainfirst}{HTML}{74C476}%
\definecolor{mainsecond}{HTML}{A1D99B}%
\definecolor{mainthird}{HTML}{C7E9C0}%
\def\MainHead{ & {\scriptsize(32+10)} & {\scriptsize(32)} & {\scriptsize(10)} & {\scriptsize(10)} & {\scriptsize(8)} & {\scriptsize(8)} & {\scriptsize(6)} & {\scriptsize(4)} & {\scriptsize(1)} & {\scriptsize(4)} & {\scriptsize(2)} & {\scriptsize(6)} & {\scriptsize(2)} & {\scriptsize(7)} & }%
\def\MainRows{%
\multicolumn{16}{@{}l}{\textit{Image-blind baselines}}\\
Empty answer & \textbf{3.2} & 2.8 & 3.6 & 3.6 & 0.0 & 0.0 & 0.0 & 0.0 & 0.0 & 0.0 & 0.0 & 0.0 & 0.0 & 13.0 & -- \\
Always abstain & \textbf{7.2} & 9.4 & 5.0 & 5.0 & 6.4 & 6.2 & 0.0 & 12.8 & 0.0 & 0.0 & 0.0 & 41.7 & 0.0 & 0.0 & -- \\
Most frequent answer & \textbf{26.7} & 23.4 & 29.9 & 30.3 & 25.3 & 23.7 & 15.5 & 25.6 & 8.5 & 8.3 & 10.0 & 47.8 & 27.6 & 21.5 & -- \\
\midrule
{\qwenbig}$^\diamond$$^\ddagger$~\cite{qwen2026qwen35} & \textbf{34.5} & 31.5 & 37.5 & 31.3 & 29.8 & 30.4 & 28.6 & 37.0 & 40.6 & 10.8 & 43.8 & 31.6 & 12.8 & 43.0 & 17.29 \\
{\glm}$^\diamond$~\cite{zai2026glm53flash,glm5team2026glm5} & \textbf{35.5} & 32.0 & 38.9 & 35.2 & 29.5 & 33.3 & 43.0 & 29.4 & 23.7 & 7.5 & 34.1 & 27.3 & 9.9 & 49.2 & \cellcolor{mainthird}1.75 \\
{\qwen}$^\diamond$~\cite{qwen2026qwen38} & \textbf{36.3} & 32.6 & 40.1 & 35.8 & 34.4 & 32.7 & 31.6 & 43.7 & 53.8 & 14.5 & 53.1 & 26.5 & 8.6 & 40.6 & 6.76 \\
{\gemlite}~\cite{google2026gemini35flashlite} & \textbf{40.5} & 36.2 & 44.8 & 40.0 & 36.2 & 37.5 & 36.2 & 38.9 & 53.0 & 12.9 & 60.5 & 42.3 & 18.8 & 38.2 & 3.94 \\
{\gemflash}~\cite{google2026gemini38flash} & \textbf{55.5} & 53.5 & 57.5 & 54.0 & 50.1 & 51.5 & 63.1 & 60.5 & 71.3 & 21.8 & 61.1 & 60.9 & 22.0 & 57.3 & 26.83 \\
{\gptluna}~\cite{openai2026gpt6luna} & \textbf{55.7} & 49.2 & 62.2 & 53.5 & 51.3 & 57.5 & 54.3 & 54.6 & 60.3 & 23.3 & 74.5 & 44.0 & 25.3 & 58.8 & \cellcolor{mainsecond}1.43 \\
{\haiku}~\cite{anthropic2026haiku55} & \textbf{60.9} & 54.4 & 67.5 & 60.4 & 66.0 & 64.6 & 50.6 & 76.9 & 80.2 & 33.6 & \cellcolor{mainsecond}88.8 & 51.4 & 19.8 & 55.5 & \cellcolor{mainfirst}0.99 \\
{\sonnet}~\cite{anthropic2026sonnet55} & \textbf{67.0} & 62.1 & 72.0 & 65.6 & 68.5 & 70.0 & 63.3 & 80.0 & 82.5 & 35.3 & \cellcolor{mainthird}86.7 & 64.1 & 22.3 & 65.8 & 14.72 \\
{\gemargon}~\cite{google2026gemini4argon} & \textbf{71.2} & 69.2 & 73.2 & 67.9 & 72.0 & 68.2 & 75.3 & 83.1 & 83.9 & \cellcolor{mainthird}46.3 & 84.1 & \cellcolor{mainsecond}75.8 & \cellcolor{mainthird}36.7 & 66.5 & 7.03 \\
{\gptsol}~\cite{openai2026gpt61sol} & \cellcolor{mainthird}\textbf{76.1} & \cellcolor{mainthird}72.4 & \cellcolor{mainthird}79.7 & \cellcolor{mainsecond}76.3 & \cellcolor{mainthird}75.1 & \cellcolor{mainthird}77.4 & \cellcolor{mainsecond}78.7 & \cellcolor{mainthird}83.2 & \cellcolor{mainthird}88.5 & \cellcolor{mainsecond}55.6 & 78.3 & 64.8 & \cellcolor{mainsecond}41.9 & \cellcolor{mainsecond}81.5 & 13.44 \\
{\opus}~\cite{anthropic2026opus55} & \cellcolor{mainsecond}\textbf{76.4} & \cellcolor{mainsecond}72.7 & \cellcolor{mainsecond}80.2 & \cellcolor{mainthird}73.7 & \cellcolor{mainfirst}80.7 & \cellcolor{mainsecond}78.2 & \cellcolor{mainthird}76.5 & \cellcolor{mainsecond}87.2 & \cellcolor{mainfirst}95.8 & 44.8 & \cellcolor{mainfirst}91.4 & \cellcolor{mainfirst}76.1 & 35.3 & \cellcolor{mainthird}76.2 & 28.61 \\
{\gptastra}~\cite{openai2026gpt6astra} & \cellcolor{mainfirst}\textbf{81.9} & \cellcolor{mainfirst}78.4 & \cellcolor{mainfirst}85.3 & \cellcolor{mainfirst}82.3 & \cellcolor{mainsecond}79.5 & \cellcolor{mainfirst}83.6 & \cellcolor{mainfirst}82.5 & \cellcolor{mainfirst}89.0 & \cellcolor{mainsecond}91.8 & \cellcolor{mainfirst}71.4 & 77.3 & \cellcolor{mainthird}73.0 & \cellcolor{mainfirst}46.4 & \cellcolor{mainfirst}85.1 & 64.09 \\
}

\begin{table*}[t]
  \centering\footnotesize
  \setlength{\tabcolsep}{3pt}
  \begin{tabular}{@{}lr!{\hspace{1.5pt}}rrr!{\hspace{1.5pt}}rr!{\hspace{1.5pt}}*{8}{r}!{\hspace{1.5pt}}r}
    \toprule
    & & \multicolumn{3}{c}{core macro} & \multicolumn{2}{c}{matched} &
      \multicolumn{8}{c}{synthetic groups (core task types)} & \\
    \cmidrule(lr){3-5}\cmidrule(lr){6-7}\cmidrule(lr){8-15}
    Model & \textbf{Overall} & syn. & real & real/pr. & syn. & real & \grp{A} & \grp{G} & \grp{H} & \grp{L} & \grp{S} & \grp{T}
      & \grp{U} & \grp{X} & \$/1k \\[-1pt]
    \MainHead \\
    \midrule
    \MainRows
    \bottomrule
  \end{tabular}
  \caption{\textbf{Main results} on the examples answered by every model. Scores range from 0 to 100. For the
  synthetic split, each group column gives the mean score across the core task types in that group. Parentheses give
  the number of task types. The core macro is the mean score across all core task types in a split. Overall is the
  mean of the synthetic and real core macros, so both splits count equally. Models are sorted by Overall, best last
  ($^\diamond$\,open weights). Real/pr.\ is the real core macro with every project weighted equally within a task type. Matched task types are core in both splits. \$/1k is the cost in US dollars per 1,000
  examples at list prices~\cite{openai2026pricing,anthropic2026pricing,google2026pricing,vercel2026qwenpricing,vercel2026glmpricing,alibaba2026qwen35plus}. Shading shows the three best models in each column, darkest first (\$/1k: the cheapest).
  The baselines use fixed answer rules without reading the drawings (\cref{sec:data:qc}). The 95\,\% confidence
  intervals for core macros are at most $\pm$\stat{ci_hw_syn_core_max} points for synthetic drawings and
  $\pm$\stat{ci_hw_real_core_max} points for real drawings ($\pm$\stat{ci_hw_overall_core_max} for Overall). $^\ddagger$\,Scored on the \stat{added_Qwen35_n} of the \stat{n_eval_items} examples it answered.}
  \label{tab:main}
\end{table*}

\providecommand{\psifstat}[2]{\ifcsname ps@stat@#1\endcsname#2\fi}
\begin{figure*}[t]
  \centering
  \includegraphics[width=\textwidth]{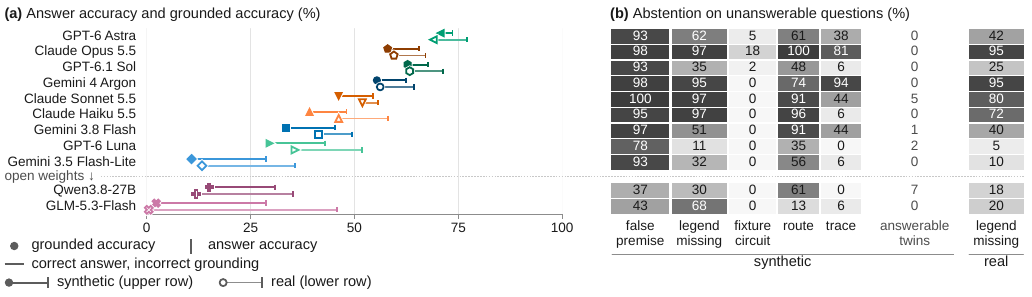}
  \vspace{-1.5em}
  \caption{\textbf{Grounding and abstention.} (a) Core task types that require an answer and the locations of
  relevant drawing elements\psifstat{fig4_n_ground_syn}{ (\stat{fig4_n_ground_syn} synthetic and
  \stat{fig4_n_ground_real} real examples)}. (b) False-premise questions and each task type with at least ten twins
  in which required text was removed. Gray numbers show abstention on the paired twins in which unrelated text was
  removed, so the question remains answerable.}
  \label{fig:analysis}
\end{figure*}

\subsection{Evaluation setup}
\label{sec:exp:setup}

We evaluate \stat{n_models_all} MLLMs: \stat{n_models_prop} proprietary models and \stat{n_models_open_all} models with open
weights.
We evaluate all models on the same sample, with up to \stat{eval_cap} examples per task type in each split
(\stat{n_eval_sampled} examples). Results cover the \stat{n_eval_items} examples that every model answered. We spread the examples across floors in the synthetic split and across projects in the real
split. Some real task types still draw most of their examples from a few projects, so \cref{tab:main} also gives the
real split metric with every project weighted equally. We keep both examples of each twin pair. Each model answers each question once, using medium reasoning effort or the closest
available setting.
Model APIs use different rules to reduce the resolution of large images~\cite{anthropic2026vision,openai2026imagesvision,google2026mediaresolution}. To give the models comparable inputs, we
resize each sheet to the largest size that the Claude API accepts without further resizing. The longer side is at most
2,576~pixels, with a median of \stat{common_res_px_median}~pixels.
The \emph{core macro} averages the scores of the \stat{n_core_syn} core task types in the synthetic split, or of the
\stat{n_core_real} core task types in the real split. A \emph{group macro} averages the core task types in one group. A
\emph{matched macro} averages the \stat{matched_fams_n} task types that are core in both splits. We calculate
95\,\% confidence intervals (CIs) by bootstrap resampling~\cite{efron1979bootstrap} of examples within each task type. For pair metrics and paired
differences, we resample whole floors or projects~\cite{field2007bootstrapping} because examples from the same floor are correlated.
We run \stat{a0_n_models} models \stat{a0_n_runs} times each with identical settings (\cref{tab:ablations}).
\rd{Between runs, a model's synthetic macro changes by a median of at most \stat{a0_med_abs_syn_max} points. We
therefore do not draw conclusions from smaller differences.}

\subsection{Main results}
\label{sec:exp:main}

\def\AblRowsMain{%
\multicolumn{3}{@{}l}{\textit{Noise floor: 3 identical runs, median $|\Delta|$ (max)}}\\
\quad Haiku & $\pm$0.2 {\scriptsize(0.3)} & $\pm$3.5 {\scriptsize(5.1)} \\
\quad Flash & $\pm$1.0 {\scriptsize(2.0)} & $\pm$2.2 {\scriptsize(2.8)} \\
\quad Flash-Lite & $\pm$1.2 {\scriptsize(1.5)} & $\pm$2.2 {\scriptsize(3.0)} \\
\addlinespace[2pt]
\multicolumn{3}{@{}l}{\textit{Low vs.\ medium effort (generated tokens per call)}}\\
\quad Opus ({\scriptsize 326\,$\to$\,532}) & $-$3.1\,{\scriptsize[$-$5.3, $-$1.0]} & \textcolor{abgrey}{$-$3.2\,{\scriptsize[$-$7.3, +0.5]}} \\
\quad Sol ({\scriptsize 314\,$\to$\,684}) & $-$2.3\,{\scriptsize[$-$4.6, $-$0.1]} & \textcolor{abgrey}{$-$1.7\,{\scriptsize[$-$4.9, +0.5]}} \\
\quad Sonnet ({\scriptsize 373\,$\to$\,393}) & \textcolor{abgrey}{$-$2.1\,{\scriptsize[$-$4.5, +0.1]}} & \textcolor{abgrey}{$-$3.0\,{\scriptsize[$-$9.4, +1.4]}} \\
\quad Haiku ({\scriptsize 694\,$\to$\,887}) & \textcolor{abgrey}{$-$1.7\,{\scriptsize[$-$4.4, +0.7]}} & \textcolor{abgrey}{$-$1.0\,{\scriptsize[$-$7.2, +5.6]}} \\
\quad Flash ({\scriptsize 1.4k\,$\to$\,6.7k}) & $-$5.1\,{\scriptsize[$-$7.7, $-$2.6]} & $-$5.6\,{\scriptsize[$-$11.1, $-$1.4]} \\
\addlinespace[2pt]
\multicolumn{3}{@{}l}{\textit{Long side of the image (visual tokens per image)}}\\
\quad Haiku, 1{,}568\,px ({\scriptsize 2{,}198}) & $-$9.4\,{\scriptsize[$-$13.0, $-$6.1]} & \textcolor{abgrey}{$-$5.7\,{\scriptsize[$-$11.2, +1.5]}} \\
\quad Haiku, 1{,}024\,px ({\scriptsize 961}) & $-$25.9\,{\scriptsize[$-$29.5, $-$22.6]} & $-$21.9\,{\scriptsize[$-$30.5, $-$13.3]} \\
\quad Astra, 1{,}024\,px ({\scriptsize 861}) & $-$33.5\,{\scriptsize[$-$39.1, $-$28.1]} & $-$27.5\,{\scriptsize[$-$35.1, $-$20.1]} \\
\quad Opus, 1{,}024\,px ({\scriptsize 948}) & $-$39.1\,{\scriptsize[$-$44.3, $-$33.6]} & $-$33.0\,{\scriptsize[$-$42.0, $-$24.1]} \\
\quad Sol, 1{,}024\,px ({\scriptsize 861}) & $-$26.3\,{\scriptsize[$-$32.1, $-$20.7]} & $-$27.7\,{\scriptsize[$-$35.2, $-$19.6]} \\
\addlinespace[2pt]
\multicolumn{3}{@{}l}{\textit{Native resolution, above the common 2{,}576\,px (visual tokens per image)}}\\
\quad Sol ({\scriptsize 14{,}197}) & \textcolor{abgrey}{+0.3\,{\scriptsize[$-$2.5, +3.2]}} & $-$5.0\,{\scriptsize[$-$8.5, $-$1.4]} \\
\addlinespace[2pt]
\multicolumn{3}{@{}l}{\textit{PNG + PDF text layer}}\\
\quad Argon$^\dagger$ & \textcolor{abgrey}{+0.1\,{\scriptsize[$-$3.7, +4.3]}} & +17.2\,{\scriptsize[+8.4, +25.4]} \\
\quad Haiku$^\dagger$ & \textcolor{abgrey}{+1.2\,{\scriptsize[$-$1.2, +4.0]}} & \textcolor{abgrey}{+1.5\,{\scriptsize[$-$3.6, +7.1]}} \\
\quad Luna & \textcolor{abgrey}{+0.2\,{\scriptsize[$-$2.6, +3.1]}} & \textcolor{abgrey}{+2.0\,{\scriptsize[$-$2.9, +7.3]}} \\
\quad Flash-Lite$^\dagger$ & +6.3\,{\scriptsize[+0.9, +11.7]} & \textcolor{abgrey}{+3.8\,{\scriptsize[$-$4.6, +11.0]}} \\
\quad Qwen & +14.9\,{\scriptsize[+9.8, +20.4]} & +15.4\,{\scriptsize[+4.2, +26.2]} \\
\quad GLM & +13.2\,{\scriptsize[+9.8, +16.5]} & +14.2\,{\scriptsize[+7.4, +19.5]} \\
}
\def\AblNamesMain{Astra = \gptastra, Opus = \opus, Sol = \gptsol, Argon = \gemargon, Sonnet = \sonnet, Haiku = \haiku, Flash = \gemflash, Luna = \gptluna, Flash-Lite = \gemlite, Qwen = \qwen, GLM = \glm}
\def\AblBaseMain{Visual tokens per image in the main run: Astra 4{,}139, Opus 4{,}459, Sol 4{,}139 and Haiku 4{,}481.}
\def\AblNMain{The Astra, Opus, Sol and Sonnet rows use 805 items (388 at 1{,}024\,px).}

\begin{table}[t]
  \centering\footnotesize
  \setlength{\tabcolsep}{3pt}
  \begin{tabular}{@{}lrr@{}}
    \toprule
    Model, setting & $\Delta$ synthetic & $\Delta$ real \\
    \midrule
    \AblRowsMain
    \bottomrule
  \end{tabular}
  \caption{\textbf{Effects of changing evaluation settings} on the ablation subset. Values are paired score
  differences from the main run, in points, with 95\,\% confidence intervals calculated over floors or projects. Gray
  values have confidence intervals that include zero. \AblNMain{} \AblBaseMain{} $^\dagger$~These runs use a gateway~\cite{vercel2026aigateway} and are compared
  with a PNG run through the same gateway. \AblNamesMain.}
  \label{tab:ablations}
\end{table}

\begin{figure}[t]
  \centering
  \includegraphics[width=0.85\columnwidth]{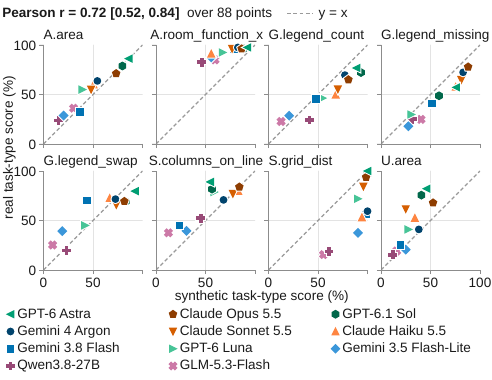}
  \vspace{-0.3em}%
  \caption{\textbf{Scores on synthetic and real drawings for matched task types.} Each panel shows one task type
  that is core in both splits, and each point one model. We calculate Pearson's $r$~\cite{pearson1895regression} over all task type--model pairs
  and estimate its 95\,\% CI with a bootstrap~\cite{efron1979bootstrap,field2007bootstrapping} over task types and, within each, floors and projects.}
  \label{fig:synreal}
\end{figure}

\rd{\stat{best_overall_model} has the highest Overall score, \stat{best_overall_core} (95\,\% CI:
\stat{best_overall_core_lo}--\stat{best_overall_core_hi}), compared with \stat{base_max_overall_core} for the best
baseline that does not use images (\cref{tab:main}). It leads \stat{second_overall_model} by
\stat{gap_best_second_overall} points.}
\rd{The \stat{n_models_open_all} models with open weights score
below all \stat{n_models_prop} proprietary models.} \rd{The largest of them, \qwenbig, scores lowest
(\stat{added_Qwen35_overall}). At medium effort, \stat{qwenbig_budget_pct}\,\% of its answers use up its thinking
budget of \stat{qwenbig_budget} tokens.}
\rd{Averaged over models, scores are lowest on lighting (\grp{L}) and on the architectural underlay of HVAC and
lighting sheets (\grp{U}). The highest score of any model is \stat{group_L_max} on \grp{L} and \stat{group_U_max} on
\grp{U}, compared with up to \stat{group_best_max} on the other groups.}
\rd{Every model scores below 50 on \stat{n_fams_best_below50_syn} core task types: \stat{fams_best_below50_list}.}

\subsection{Analysis}
\label{sec:exp:analysis}

\rd{The analyses below leave out \qwenbig: \stat{qwenbig_budget_pct}\,\% of its answers use up its whole thinking
budget, and \stat{qwenbig_empty_pct}\,\% are empty.}

\paragraph{Correct answers with incorrect grounding.}
The synthetic core set includes \stat{n_grounded_items_syn} questions that require both an answer and grounding
(\cref{fig:analysis}a). \rd{Among models that use the requested coordinate format, grounded accuracy is
\stat{grounded_gap_syn_min}--\stat{grounded_gap_syn_max} points lower than answer accuracy. One of these models,
\stat{ungrounded_share_syn_max_model}, fails to locate the relevant drawing elements in
\stat{ungrounded_share_syn_max}\,\% of its correct answers.}
\rd{Among task types, the gap between answer accuracy and grounded accuracy, averaged over all models, is largest on
\stat{grounded_gap_fam_max_tex}. On average, models answer \stat{grounded_gap_fam_max_ans}\,\% of these questions
correctly, but only \stat{grounded_gap_fam_max_gr}\,\% of responses have both a correct answer and correct grounding.}
\rd{\stat{models_off_frame_list} uses pixel coordinates in \stat{out_of_frame_max_syn}\,\% of its grounding answers, despite
being asked to use normalized coordinates. When we request pixel coordinates instead, its point F1 rises from
\res{glm-5.3-flash}{abl_coords_px_pf1_a} to \res{glm-5.3-flash}{abl_coords_px_pf1_b}. The same change lowers the
synthetic scores of the Gemini models by up to \stat{coords_px_max_drop} points (\stat{coords_px_max_drop_model}). No single coordinate format suits every model.}

\paragraph{Nonexistent tags and deleted drawing elements.}
\rd{Proprietary models reject \stat{fp_reject_syn_min_prop}--\stat{fp_reject_syn_max}\,\% of questions about a tag or
circuit that does not appear on the drawing, by abstaining or answering zero. Models with open weights reject at most \stat{fp_reject_syn_max_open}\,\%
of these questions (\cref{fig:analysis}b). Models are less reliable when we delete a tag, label or legend row needed to answer a
question. On the \stat{n_twin_pairs_syn} synthetic twins with required drawing elements removed, even the model that
abstains most often, \stat{unans_abstained_syn_max_model}, abstains on only \stat{unans_abstained_syn_max}\,\% of the
questions. On lighting twins with removed circuit labels, no model abstains on more than
\stat{unans_T.fixture_circuit_syn_max}\,\%.}
\rd{When models answer these lighting questions instead of abstaining, the circuit they name is the deleted one in
only \stat{tfc_named_deleted_circuit}\,\% of the \stat{tfc_named_n} answers (all models pooled). This suggests that
models struggle to trace the wiring.}

\paragraph{Edited legends and door numbers.}
We test \stat{n_swap_pairs_syn} synthetic pairs with swapped legend descriptions. \rd{Depending on the model, counts
follow the edited legend in \stat{swap_doc_follow_syn_min}\,\% (\stat{swap_doc_follow_syn_min_models}) to
\stat{swap_doc_follow_syn_max}\,\% (\stat{swap_doc_follow_syn_max_models}) of the pairs. For
\stat{models_prior_gt_doc_syn_list}, counts follow the original legend more often than the edited one.}
We also test \stat{renum_pairs_T.door_link_renum} pairs that ask which rooms a door connects. \rd{After we renumber the
doors, \stat{renum_T.door_link_renum_n_drop} of the \stat{n_models} models score lower than on the original examples,
with a maximum drop of \stat{renum_T.door_link_renum_drop_max} points.} \rd{This suggests that these models partly
rely on a door's number to identify the rooms it connects.}

\paragraph{Image resolution and extracted text.}
\rd{Lower image resolution reduces the score of every model tested in this comparison, even though the full sheet
remains visible (\cref{tab:ablations}). \haiku loses \res{claude-haiku-5-5}{abl_a2_px1024_syn_abs} points when the
image's longer side is reduced to 1,024~pixels, and \gptastra, \gptsol and \opus lose
\stat{abl_frontier_px_min_drop}--\stat{abl_frontier_px_max_drop} points. \gemflash loses
\res{gemini-3.8-flash}{abl_a2_media_low_syn_abs} points at its lowest image-resolution setting.}
\rd{A higher resolution does not help \gptsol: at native resolution its score changes by \stat{abl_frontier_native_syn}
points on synthetic and \stat{abl_frontier_native_real} points on real drawings.}
\rd{Pooled over the tested resolutions, \haiku scores \stat{symbin_lt10} on legend questions whose symbols span fewer than 10 pixels, compared with
\stat{symbin_ge10_min}--\stat{symbin_ge10_max} for larger symbols.}
\rd{Providing the PDF text layer as lines of text with their positions raises the scores of \stat{model_list_open} by
\stat{text_gain_open_min}--\stat{text_gain_open_max} points. The scores of \stat{text_null_list} remain unchanged.}
These results suggest that difficulty reading small text contributes to the weaker models' lower scores.

\paragraph{Synthetic and real drawings.}
\rd{For the
\stat{matched_fams_n} task types that are core in both splits, average scores rank the \stat{n_models} models almost
identically (Spearman $\rho=\stat{matched_models_rho}$). Across models, these two average scores differ by a median of
\stat{matched_model_absdiff_median} points and at most \stat{matched_model_absdiff_max} points.}

\rd{Scores for individual task types differ more between the two splits. Across all combinations of models and
matched task types, the Pearson correlation~\cite{pearson1895regression} between synthetic and real scores is $r=\stat{matched_fams_r}$ (95\,\% CI:
\stat{matched_fams_r_lo}--\stat{matched_fams_r_hi}; \cref{fig:synreal}). A task type's mean score differs by up to
\stat{matched_famdiff_absmax} points between the splits, on \task{S.grid\_dist}. Most of its real examples require
measuring a distance using the drawing's scale, rather than reading a printed dimension.}
\rd{The real core macro is higher than the synthetic one, by a median of \stat{core_gap_med} points. Part of this gap
comes from sampling: in some real task types, most examples come from a few projects with easier drawings. With every
project weighted equally, the median gap falls to \stat{core_gap_proj_med} points (\cref{tab:main}).}
\rd{Layout complexity also differs. Synthetic floors have \stat{cx_ratio_lo}--\stat{cx_ratio_hi} times as many rooms,
doors and windows as our real drawings (medians). On the \stat{cx_n_items} real examples of the three layout task
types in both splits, a drawing that is one standard deviation more complex scores \stat{cx_slope} points lower than
other drawings of the same project and task type (95\,\% CI: \stat{cx_slope_lo}--\stat{cx_slope_hi}).} We can therefore use
synthetic data to estimate model rankings on real drawings. Exact scores also depend on how complex the drawings
are.

\section{Conclusion}
\label{sec:concl}

\bench asks questions about construction drawings that require several reasoning steps and grounding. \rd{The strongest MLLMs in our evaluation read legends and grids well, but all models struggle to
trace wiring and routes.} \rd{They often give the right answer with incorrect grounding and fail to notice when relevant
drawing elements have been deleted.} \rd{The synthetic and real splits rank models almost identically.} This suggests that we can use
synthetic data to select models for real drawings and track their performance.
Our study has several limitations. In the main evaluation, each model answers each question once. We use separate
repeated runs to estimate the variation this causes. We use task types
with few examples only to examine model behavior and exclude them from the main score. We will release the synthetic tasks, including input images,
questions and ground truth answers, along with the evaluation code.

\end{document}